\documentclass[11pt,a4paper]{article}
\usepackage[T1]{fontenc}
\usepackage[utf8]{inputenc}
\usepackage{lmodern}
\usepackage[margin=27mm]{geometry}
\usepackage{amsmath,amssymb,amsthm,mathtools,bm}
\usepackage{microtype,enumitem,needspace}
\usepackage[round,authoryear]{natbib}

\usepackage[dvipsnames]{xcolor}
\usepackage{hyperref}
\hypersetup{colorlinks=true,linkcolor=MidnightBlue,citecolor=MidnightBlue,
urlcolor=MidnightBlue,pdftitle={Noise Warm-up and Confidence Calibration in Residual Networks},pdfauthor={Yuzhong Cheng}}
\usepackage[nameinlink,noabbrev,capitalise]{cleveref}
\crefname{assumption}{Assumption}{Assumptions}
\Crefname{assumption}{Assumption}{Assumptions}
\usepackage{fancyhdr}
\setlist{topsep=3pt,itemsep=3pt,leftmargin=*}
\allowdisplaybreaks[2]
\numberwithin{equation}{section}
\newtheorem{theorem}{Theorem}[section]
\newtheorem{proposition}[theorem]{Proposition}
\newtheorem{corollary}[theorem]{Corollary}

\theoremstyle{definition}
\newtheorem{assumption}[theorem]{Assumption}

\theoremstyle{remark}

\newcommand{\R}{\mathbb R}
\newcommand{\E}{\mathbb E}
\newcommand{\one}{\mathbf 1}
\newcommand{\Id}{\mathrm I}
\newcommand{\KL}{D_{\mathrm{KL}}}
\newcommand{\Cov}{\operatorname{Cov}}
\newcommand{\tr}{\operatorname{tr}}
\newcommand{\diag}{\operatorname{diag}}
\newcommand{\sym}{\operatorname{sym}}
\newcommand{\softmax}{\operatorname{softmax}}
\newcommand{\Acc}{\operatorname{Acc}}
\newcommand{\Cal}{\operatorname{Cal}}
\newcommand{\TV}{\mathrm{TV}}
\newcommand{\op}{\mathrm{op}}
\newcommand{\Frob}{\mathrm F}
\newcommand{\dd}{\,\mathrm d}
\newcommand{\inner}[2]{\left\langle #1,#2\right\rangle}
\newcommand{\norm}[1]{\left\|#1\right\|}
\newcommand{\Wcal}{\mathcal W}
\newcommand{\Lcal}{\mathcal L}
\newcommand{\Hcal}{\mathcal H}
\title{Noise Warm-up and Confidence Calibration\\in Residual Networks}
\author{Yuzhong Cheng\\[3pt]
  \small Institute of Mathematics for Industry, Kyushu University\\
  \small 744 Motooka, Nishi-ku, Fukuoka 819-0395, Japan\\
  \small\href{mailto:cheng.yuzhong.451@m.kyushu-u.ac.jp}{\texttt{cheng.yuzhong.451@m.kyushu-u.ac.jp}}}
\date{}
\begin{document}
\maketitle
\begin{abstract}
Noise warm-up can improve calibration after supervised training,
yet directly rescaling the initial output head can yield a larger
gain. We study finite residual networks trained by population
gradient flow, first on noise with uniform class targets and then
on the task. Under local smoothness, we expand the expected
calibration error in the scale of a bounded, centered, row-exchangeable
random head with isotropic second moment. At second order, head
contraction and representation displacement contribute separately.
In a tanh network initialized with zero branch output matrices and
scaled identity inner maps, Gaussian, uniform and Rademacher product
laws with matching means and covariances induce the same leading
contraction. Assume compact task support, uniform score and posterior
margins and a positive feature signal. For a small activation scale,
short supervised time and sufficiently small head, all three warm-ups
reduce expected error relative to training without warm-up. They
increase mean confidence in an underconfident regime while preserving
predicted classes almost surely for each head in the support.
Relative to direct rescaling by the common contraction factor,
representation displacement raises expected error, least for Gaussian
noise and most for Rademacher noise. Arbitrarily small smooth
perturbations at fixed mean and covariance can further improve
on Gaussian warm-up.
\end{abstract}

\section{Introduction}
\label{sec:introduction}

Training a classifier on noise with independent random labels can
improve its calibration after supervised training \citep{Cheon2026}.
The logits concentrate near zero during this preliminary stage.
How much of the subsequent calibration gain can we recover simply
by rescaling the initial weights and bias of the final affine map,
or \emph{output head}?

We show that rescaling can give a larger gain. In the finite
\(\tanh\) residual network we analyze, Gaussian, uniform and
Rademacher noise with matching means and covariances induce the
same leading head contraction. Warm-up also moves the residual
parameters. This movement offsets part of the benefit of contraction,
and the size of the offset distinguishes the three laws.

We model the training-from-scratch protocol of \citet{Cheon2026}
by population gradient flow. In the first stage, \emph{noise warm-up},
averaging over independent uniform labels gives a uniform class
target at each synthetic input. We call the distribution of these
inputs the \emph{auxiliary law}. We train the head and residual
blocks in both stages. The baseline omits warm-up and uses the same
initialization and supervised training time.

\paragraph{Calibration after supervision.}
We compare the population \(L^1\) error between confidence and
conditional accuracy at that confidence, averaged over the random
initial head.

Two margins isolate the effect of confidence at short supervised
times. A uniform gap between the two largest initial task scores
fixes the predicted class almost surely for each sufficiently
small head. We assume that the posterior probability of that class
exceeds chance by a uniform margin. Since confidence is still
near chance, all classifiers are underconfident and their errors
equal their common accuracy minus their respective mean confidences.
In this regime warm-up shrinks initial logits and can
\emph{increase} expected confidence after supervision.

\paragraph{The two effects of warm-up.}
At a zero head the population warm-up gradient vanishes. We expand
about this state in the scale \(\varepsilon\) of a centered random
head. Head contraction starts at first order, but row symmetry
makes its linear contribution vanish on average. Representation
displacement starts at second order. Both effects therefore enter
the coefficient of \(\varepsilon^2\).

View the final calibration error as a function of the state at
the start of supervision. Under local smoothness, head contraction
acts through the curvature of this function and mean representation
displacement through its gradient. The auxiliary law enters only through
the second moment of the initial features and their cross moment
with a directional derivative (\cref{thm:response}).
\Cref{thm:improvement} gives a sufficient
condition for strict improvement using only the initial network
and the data laws.

\paragraph{Matching the leading contraction.}
We initialize the branch output matrices at zero and the inner maps
at \(x\mapsto\beta x\). The blocks initially act as the identity,
so matching input means and covariances fixes the leading head
contraction. For \(\tanh\) and i.i.d.\ symmetric coordinates of unit
variance, the dependence of the second-order coefficient on the
law reduces to \(\E[Z\tanh(\beta Z)]\) for one coordinate \(Z\).

For compact task support, the two margins and a positive feature
signal, \cref{thm:ordering} ranks all five procedures. Expected
error increases strictly from direct rescaling to Gaussian,
uniform and Rademacher warm-up, then to the baseline. We first
choose the activation scale \(\beta\) small, then a short positive
supervised time and finally a sufficiently small \(\varepsilon\).
The short-time coefficients for the three laws first differ at
order \(\beta^4\), through the coordinate fourth moments.
For activations with a linear odd part, the distinction at order
\(\varepsilon^2\) disappears for centrally symmetric laws with
mean zero and identity covariance (\cref{prop:activation}).

Gaussian noise gives the lowest error among the three laws, yet a
smooth perturbation arbitrarily close to it can lower the exact
expected error at fixed mean and covariance (\cref{cor:nonoptimal}).
The proof controls the derivative of the remainder as well as the
second-order coefficient.

\subsection*{Relation to prior work}

\paragraph{Noise training and uniform targets.}
\citet{Cheon2026} link initial overconfidence to large logits
(Fig.~3) and report calibration gains across noise types and
variances in their discussion of Supplementary Figs.~10--11.
They use ten confidence bins and compare classifiers at matched
accuracy in Fig.~4b. Our comparison uses the unbinned population
error and establishes agreement on individual predictions.
Post-hoc temperature scaling \citep{Guo2017} and more general
order-preserving maps \citep{Rahimi2020} preserve class rankings
by construction. For warm-up, agreement of the predictions requires
control of two training trajectories.

Label smoothing mixes task labels with uniform targets during
supervision and can affect both representations and calibration
\citep{Muller2019}. Reversing the Kullback--Leibler divergence
in its uniform-target penalty gives a confidence penalty
\citep{Pereyra2017}. Multiclass outlier exposure adds a uniform-target
loss on auxiliary inputs to the supervised objective
\citep{Hendrycks2019}. In noise warm-up this loss is removed before
supervision. Its effect passes through the starting state alone.

\paragraph{Calibration guarantees and regularity.}
\citet[Theorem~3.1]{Zhang2022} prove a reduction in the same population
error for a Fisher linear classifier trained with suitable Mixup
weights in a high-dimensional binary Gaussian mixture. Their
guarantee holds with high probability over the sample. We fix the
task law and average over initialization.

The sign of the calibration residual depends on the model.
\citet{Bai2021} prove overconfidence for logistic
regression in a well-specified, underparameterized binary model
and exhibit underconfidence at some prediction levels for a
different activation and loss.

Top-label calibration additionally conditions on the predicted class
\citep{Gupta2022}, and multiclass criteria can test the full
probability vector \citep{Widmann2019}. Even the confidence error
alone can jump when a set of equally confident predictions splits
into groups with different accuracies \citep{Blasiok2023}.
\citet[Theorem~3.10]{Chidambaram2024} characterize continuity
of binary calibration error in \(L^p\) and propose logit smoothing.
Our margins fix the binary correctness indicator and the sign of
the calibration residual locally, allowing us to differentiate
the unsmoothed error. \Cref{app:crossings} treats signed calibration
densities with simple zeros.

\paragraph{Initialization and training dynamics.}
Fixup sets the final layer of each residual branch and the classifier
to zero \citep{Fixup2019}. We retain the zero branch outputs and
use a small random head so that warm-up can change the parameters.
\citet{Agarwala2023} use the tangent kernel \citep{Jacot2018}
to analyze the effects of initial logit scale and inverse
temperature on early softmax training. We use the same differential
identity at fixed temperature, retaining the contributions of both
the head and the residual blocks. Classical convex order
\citep{Shaked2007} compares the squared noise coordinates. The sign
of the supervised derivative converts the resulting moment
inequality into the calibration ordering.

\paragraph{Sensitivity to auxiliary data.}
Influence functions measure the effect of reweighting training
examples on predictions \citep{Koh2017}. \citet{Chen2020} trace
predictions after fine-tuning back to individual pretraining examples.
We differentiate the response
coefficient with respect to the auxiliary law (\cref{prop:variation}).
For the Gaussian to minimize this coefficient locally at fixed mean
and covariance, its influence function must be a polynomial of
degree at most two (\cref{thm:stationarity}). Under moment bounds,
\cref{prop:stability} gives Lipschitz continuity of the coefficient
in quadratic Wasserstein distance.

\section{Problem formulation}
\label{sec:model}

\subsection{Classifier and training protocol}

Let \((X,Y)\) have task law \(P\) on
\(\R^d\times\{1,\ldots,N\}\), \(N\ge2\), with input marginal \(P_X\)
and posterior vector \(\eta(x)=(P(Y=k\mid X=x))_{k=1}^N\).
For a residual network \citep{He2016} with \(L\) blocks we use the recursion
\begin{equation}
 h_0(x)=x,\qquad
 h_{\ell+1}(x)=h_\ell(x)+\frac1L U_\ell
       \phi(V_\ell h_\ell(x)+c_\ell),
 \quad \ell=0,\ldots,L-1.
 \label{eq:resnet}
\end{equation}
Here \(U_\ell\in\R^{d\times m_\ell}\),
\(V_\ell\in\R^{m_\ell\times d}\), and \(c_\ell\in\R^{m_\ell}\).
The activation \(\phi\) acts coordinatewise. Write \(\psi\) for the
residual parameters, \(h_\psi=h_L\), and \(r=d+1\). Set
\begin{equation}
 q_\psi(x)=\binom{h_\psi(x)}1\in\R^r,\quad
 z_\theta(x)=Hq_\psi(x),\quad
 p_\theta(x)=\softmax(z_\theta(x)),\quad \theta=(H,\psi).
 \label{eq:classifier}
\end{equation}
The last column of \(H\) is the output bias. We center the logits by taking
\[
 H\in\Hcal:=\{B\in\R^{N\times r}:\one^\top B=0\},\qquad
 u_N=\one/N,\qquad \Pi_N=\Id_N-\one\one^\top/N.
\]
We use Euclidean inner products, with Frobenius inner products on
matrix blocks. Write \(e_i\) for the coordinate vectors and
\(\|\cdot\|_{\Frob},\|\cdot\|_{\op}\) for the Frobenius and operator norms.

For an auxiliary law \(Q\) on \(\R^d\), the two losses are
\begin{equation}
 \Wcal_Q(\theta)=\E_{X\sim Q}\KL(u_N\|p_\theta(X)),\qquad
 \Lcal_P(\theta)=\E_{(X,Y)\sim P}[-\log p_{\theta,Y}(X)].
 \label{eq:objectives}
\end{equation}
Averaging over independent uniform labels gives population
cross-entropy \(\Wcal_Q+\log N\). Write \(\Psi_s^Q,\Phi_t^P\)
for the gradient flows of \(\Wcal_Q,\Lcal_P\), respectively, with
unit learning rates on all blocks. During warm-up,
\begin{align}
 \dot H&=-\E_Q[(p_\theta-u_N)q_\psi^\top],\notag\\
 \dot\psi&=-\E_Q[(D_\psi q_\psi)^\top H^\top(p_\theta-u_N)].
 \label{eq:warm-flow}
\end{align}
Here we suppress the input \(X\). Supervision replaces
\(Q,u_N\) by \(P_X,\eta(X)\). Both flows preserve \(\Hcal\).
For warm-up time \(\tau\) and supervised time \(T\), we compare
\begin{equation}
 \theta_T^Q=\Phi_T^P(\Psi_\tau^Q(\theta_0)),\qquad
 \theta_T^{\mathrm{base}}=\Phi_T^P(\theta_0).
 \label{eq:training-protocol}
\end{equation}

\subsection{Calibration, initialization, and regularity}

With a fixed measurable tie rule, put
\[
 j_\theta(x)=\arg\max_k p_{\theta,k}(x),\qquad
 c_\theta(x)=\max_k p_{\theta,k}(x),\qquad
 I_\theta=\mathbf1_{\{Y=j_\theta(X)\}}.
\]
The population \(L^1\) confidence calibration error and accuracy are
\begin{equation}
 \Cal_P(\theta)=
 \E_P\bigl|\E_P[I_\theta\mid c_\theta(X)]-c_\theta(X)\bigr|,
 \qquad \Acc_P(\theta)=\E_P I_\theta.
 \label{eq:calibration}
\end{equation}

\begin{assumption}[Initialization and smoothness]
\label[assumption]{ass:regularity}
The initial state is \(\theta_0=(\varepsilon A,\psi_0)\), where
\(\psi_0\) is fixed and \(A\in\Hcal\) is bounded. Its law is invariant
under row permutations and satisfies
\(\E_A A^\top A=\kappa\Id_r\), with \(\kappa>0\).
The activation is smooth, has at most linear growth, and has bounded
derivatives of orders one through five. The input laws have all
polynomial moments. Alternatively, on each compact parameter set,
assume integrable envelopes for the individual losses in
\eqref{eq:objectives} and their parameter derivatives through order
five under the respective laws, with the feature moments used in each
result finite. We call auxiliary laws satisfying these integrability
conditions admissible.
\end{assumption}

Row symmetry and centering give
\begin{equation}
 \E_AA=0,\qquad
 \E_A[A_{i\alpha}A_{j\beta}]
 =\sigma_A^2(\Pi_N)_{ij}\mathbf1_{\{\alpha=\beta\}},
 \qquad \sigma_A^2=\frac{\kappa}{N-1}.
 \label{eq:initial-covariance}
\end{equation}
For each column pair the cross-moment matrix has constant diagonal
and off-diagonal entries, zero row sums and trace
\(\kappa\mathbf1_{\{\alpha=\beta\}}\). A uniform law on a centered
sphere in \(\Hcal\) is one example.

On compact parameter sets, features and logits grow at most linearly
in \(x\). Each differentiated weight contributes at most one feature
factor, so their order-\(j\) derivatives are bounded by
\(C_j(1+\|x\|)^j\), \(1\le j\le5\). Bounded positive-order derivatives
of log-sum-exp give the same bounds for the losses. Thus
\cref{ass:regularity} yields \(C^5\) losses and \(C^4\) flows.
For either loss \(\mathcal L\), Cauchy--Schwarz and
\(\int_0^t\|\dot\theta_s\|^2\dd s\le\mathcal L(\theta_0)\)
preclude finite-time escape. Remainders are uniform over the support
of \(A\), with architecture and times fixed unless stated otherwise.

\section{The second-order response to noise warm-up}
\label{sec:response}

\subsection{Head contraction and representation displacement}

To expand the warm-up flow about the zero head, set
\begin{equation}
 \bar\theta=(0,\psi_0),\quad q_0=q_{\psi_0},\quad
 J_0(x)=D_\psi q_{\psi_0}(x),\quad
 \Sigma_Q=\E_Q[q_0q_0^\top],\quad
 E_Q(s)=e^{-s\Sigma_Q/N}.
 \label{eq:warm-notation}
\end{equation}
Put \(D_Q=\Id_r-E_Q(\tau)^2\succeq0\). Along
\(\theta_s=(H_s,\psi_s)=\Psi_s^Q(\theta_0)\), pairing the head
equation with \(H_s\) and using
\(\log(p_{\theta_s}/u_N)-z_{\theta_s}\in\operatorname{span}\{\one\}\)
gives
\begin{equation}
 \frac{\dd}{\dd s}\frac12\|H_s\|_{\Frob}^2
 =-\E_Q\{\KL(p_{\theta_s}\|u_N)+\KL(u_N\|p_{\theta_s})\}\le0.
 \label{eq:head-dissipation}
\end{equation}
\begin{proposition}[Warm-up expansion]
\label[proposition]{prop:warm-expansion}
Under \cref{ass:regularity}, uniformly for \(0\le s\le\tau\),
\begin{align}
 H_s&=\varepsilon AE_Q(s)+\varepsilon^2B_{Q,s}(A)
                  +O(\varepsilon^3),\notag\\
 \psi_s&=\psi_0+\varepsilon^2\xi_{Q,s}(A)+O(\varepsilon^3),
 \label{eq:warm-expansion}
\end{align}
where \(\E_A B_{Q,s}(A)=0\) and
\begin{equation}
 m_Q:=\E_A\xi_{Q,\tau}(A)
 =-\frac{\kappa}{N}\int_0^\tau
       \E_Q[J_0(X)^\top E_Q(s)^2q_0(X)]\dd s.
 \label{eq:mean-displacement}
\end{equation}
\end{proposition}

The two factors in \(H_s^\top(p_{\theta_s}-u_N)\) in
\eqref{eq:warm-flow} vanish at the zero head. Thus the
\emph{representation displacement} \(\psi_s-\psi_0\) starts at
order \(\varepsilon^2\). The first-order head change averages to zero.

\subsection{Two feature moments determine the response}

Let \(\mathcal C_T(\theta)=\Cal_P(\Phi_T^P(\theta))\), so its
derivatives include the full supervised flow. Local smoothness
follows under the margins in \cref{sec:improvement} at short
positive times on compact task support, or under the density
conditions in \cref{app:crossings}.

Let \(g_T=\nabla_\psi\mathcal C_T(\bar\theta)\). For an orthonormal
basis \(v_1,\ldots,v_{N-1}\) of \(\one^\perp\), define
\begin{equation}
 (\mathsf K_T)_{\alpha\beta}
 =\sum_{a=1}^{N-1}
 D^2_{HH}\mathcal C_T(\bar\theta)
 [v_ae_\alpha^\top,v_ae_\beta^\top].
 \label{eq:partial-trace}
\end{equation}
This partial trace over class directions is independent of the basis. Set
\begin{equation}
 w_T(x)=J_0(x)g_T,\qquad
 \mathsf B_{Q,T}=\E_Q[\sym(q_0w_T^\top)],\qquad
 \sym(B)=\tfrac12(B+B^\top).
 \label{eq:drift-moment}
\end{equation}
Here \(w_T(x)\) is the feature derivative in direction \(g_T\).

\begin{theorem}[Second-order calibration response]
\label{thm:response}
Suppose \cref{ass:regularity} holds and \(\mathcal C_T\) is
\(C^3\) near \(\bar\theta\). Then
\begin{equation}
 \E_A[\Cal_P(\theta_T^Q)-\Cal_P(\theta_T^{\mathrm{base}})]
 =\varepsilon^2c_{T,\tau}(Q)+O(\varepsilon^3),
 \label{eq:calibration-response}
\end{equation}
where
\begin{align}
 c_{T,\tau}(Q)
 &=-\frac{\sigma_A^2}{2}
       \tr[\mathsf K_T(\Id_r-e^{-2\tau\Sigma_Q/N})]\notag\\
 &\quad-\frac{\kappa}{N}\int_0^\tau
       \tr[e^{-2s\Sigma_Q/N}\mathsf B_{Q,T}]\dd s.
 \label{eq:two-moment-response}
\end{align}
The first term is the response to head contraction. The second is
\(g_T^\top m_Q\), the response to mean representation displacement.
\end{theorem}

The auxiliary law enters \eqref{eq:two-moment-response} only through
\(\Sigma_Q\) and \(\mathsf B_{Q,T}\). Call \(Q\) \emph{standardized}
if it has mean zero and covariance \(\Id_d\). When \(h_{\psi_0}(x)=x\),
all standardized laws give \(\Sigma_Q=\Id_r\). The derivative
\(J_0(x)\) can still be nonlinear in \(x\), so \(\mathsf B_{Q,T}\)
can distinguish them.

\section{Calibration improvement with unchanged predictions}
\label{sec:improvement}

\subsection{A sufficient condition at initialization}

Assume \(P_X\) has compact support. At the zero head the initial
supervised velocity of the logits is \(a(x)\), where
\begin{equation}
 s(x)=\eta(x)-u_N,\qquad
 \mathsf S=\E_{P_X}[s(X)q_0(X)^\top],\qquad
 a(x)=\mathsf S q_0(x).
 \label{eq:initial-signal}
\end{equation}
Let \(j_0(x)\) be a measurable maximizer of the score \(a(x)\).
Assume that for some \(\gamma,\alpha>0\) the score and posterior
margins satisfy
\begin{equation}
 a_{j_0(x)}(x)-a_k(x)\ge\gamma\quad(k\ne j_0(x)),\qquad
 \eta_{j_0(x)}(x)\ge N^{-1}+\alpha,
 \quad P_X\text{-a.e.}
 \label{eq:margin-conditions}
\end{equation}
The logits from \(\bar\theta\) are \(Ta(x)+O(T^2)\) uniformly on
the support. For short positive \(T\), the score margin fixes the
predicted class at \(j_0(x)\) throughout a ball of initial states
of radius \(bT\) about \(\bar\theta\). The posterior margin keeps
confidence below the probability of correctness even after conditioning
on confidence. Hence error equals accuracy minus mean confidence.

For \(0<\lambda\le\Lambda\) with
\(\lambda\Id_r\preceq\Sigma_Q\preceq\Lambda\Id_r\), define
\begin{align}
 s_*&=\max_{1\le k\le N}\|s_k\|_{L^\infty(P_X)},\qquad
 \mathcal A_P=\E_{P_X}[\|q_0(X)\|^2a_{j_0(X)}(X)],\notag\\
 \mathcal J_R&=\E_R\|J_0(X)\|_{\Frob}^2,\qquad
 \mathcal Q_R=\E_R\|q_0(X)\|^2,
 \quad R=P_X,Q,\notag\\
 \Xi_Q&=\mathcal A_P-\frac{Ns_*}{\lambda}
 \left[\Lambda\mathcal J_{P_X}
 +(N-1)\sqrt{\mathcal J_{P_X}\mathcal Q_{P_X}
                       \mathcal J_Q\mathcal Q_Q}\right].
 \label{eq:initial-gap}
\end{align}

\begin{theorem}[Improvement with unchanged predicted classes]
\label{thm:improvement}
Suppose \cref{ass:regularity} and \eqref{eq:margin-conditions} hold,
the task input law has compact support, and
\(\lambda\Id_r\preceq\Sigma_Q\preceq\Lambda\Id_r\) with
\(0<\lambda\le\Lambda\). Fix \(\tau>0\). If \(\Xi_Q>0\), there are constants
\(T_0,c>0\) such that, whenever \(0<T\le T_0\) and
\(0<\varepsilon\le cT\),
\begin{equation}
 \E_A[\Cal_P(\theta_T^Q)-\Cal_P(\theta_T^{\mathrm{base}})]
 \le-\frac{\sigma_A^2}{2N^2}
 (1-e^{-2\tau\lambda/N})\Xi_Q\,\varepsilon^2T<0.
 \label{eq:strict-improvement}
\end{equation}
For every initialization in the support of \(A\), both classifiers
predict \(j_0(x)\), \(P_X\)-almost surely, and
\begin{equation}
 \Acc_P(\theta_T^Q)=\Acc_P(\theta_T^{\mathrm{base}})
 =\E_{P_X}[\eta_{j_0(X)}(X)].
 \label{eq:unchanged-accuracy}
\end{equation}
\end{theorem}

By class symmetry, the probability assigned to \(j_0(X)\) averages
to \(1/N\) before supervision in both procedures. To compare its
initial growth rates, define
\[
 \mathcal S(\psi)=\E_{X,X'}
 [s_{j_0(X)}(X')\langle q_\psi(X),q_\psi(X')\rangle],
\]
where \(X,X'\) are independent with law \(P_X\). Holding \(j_0\) and
the task law fixed, \cref{app:improvement} gives
\begin{equation}
 \E_A[\Cal_P(\theta_T^Q)-\Cal_P(\theta_T^{\mathrm{base}})]
 =\varepsilon^2T\mathfrak c_\tau(Q)
       +O(\varepsilon^2T^2+\varepsilon^3T),
 \label{eq:short-time-response}
\end{equation}
for \(0<\varepsilon\le cT\) and short positive \(T\), where
\begin{align}
 \mathfrak c_\tau(Q)
 &=-\frac{\sigma_A^2}{N^2}
       \E_{P_X}[(q_0^\top D_Qq_0)a_{j_0(X)}(X)]\notag\\
 &\quad+\frac{\sigma_A^2}{N}
       \E_{X,X'}[s_{j_0(X)}(X')\tr(D_QJ_0(X)J_0(X')^\top)]
       -\frac1N D\mathcal S(\psi_0)[m_Q].
 \label{eq:short-time-coefficient}
\end{align}
The first term is negative. The others measure representation
learning during supervision and displacement during warm-up.
Bounding both in absolute value gives
\(\mathfrak c_\tau(Q)\le -\sigma_A^2(1-e^{-2\tau\lambda/N})\Xi_Q/N^2\).
Letting \(\varepsilon\to0\) at fixed \(T\) in \eqref{eq:calibration-response}
and \eqref{eq:short-time-response} after division by \(\varepsilon^2\)
gives \(c_{T,\tau}(Q)=T\mathfrak c_\tau(Q)+O(T^2)\).

\subsection{A depth bound and a cluster model}

Under uniform bounds on the residual block coefficients and widths,
constants \(C_q,C_J\), independent of \(L\), satisfy
\begin{equation}
 \|q_0(x)\|^2\le C_q^2(1+\|x\|^2),\qquad
 \|J_0(x)\|_{\Frob}^2\le\frac{C_J^2}{L}(1+\|x\|^2).
 \label{eq:depth-bounds}
\end{equation}
See \cref{app:coefficients} for explicit constants. Set
\(M_2(R)=\E_R[1+\|X\|^2]\).

\begin{corollary}[A finite-depth sufficient condition]
\label[corollary]{cor:depth}
Assume \cref{ass:regularity}, \eqref{eq:margin-conditions},
\eqref{eq:depth-bounds}, compact task support, and
\(\lambda\Id_r\preceq\Sigma_Q\preceq\Lambda\Id_r\) with
\(0<\lambda\le\Lambda\). Then the gap \(\Xi_Q\) is positive if
\begin{equation}
 L>\frac{N^2s_*C_J^2M_2(P_X)}{(N-1)\gamma\lambda}
       \{\Lambda+(N-1)C_q^2M_2(Q)\}.
 \label{eq:depth-threshold}
\end{equation}
For \(Q=Q_{\mathrm G}:=\mathcal N(0,\Id_d)\), if
\(\sup_x\|Dh_{\psi_0}(x)-\Id_d\|_{\op}\le\delta<1\) and
\(\|\E_{Q_{\mathrm G}}h_{\psi_0}(X)\|\le M_h\), one may take
\begin{equation}
 \lambda=\frac{(1-\delta)^2}{(1+M_h)^2},\qquad
 \Lambda=C_q^2(1+d),\qquad M_2(Q_{\mathrm G})=1+d.
 \label{eq:gaussian-moment-bounds}
\end{equation}
\end{corollary}

\paragraph{A cluster model.}
Suppose disjoint compact clusters
\(K_1,\ldots,K_N\) cover the task inputs almost surely, with
\(\pi_k=P_X(K_k)>0\). Let
\(\mu_k=\E_{P_X}[q_0(X)\mid X\in K_k]\), and set
\(\eta(x)=u_N+\vartheta(e_k-u_N)\) on \(K_k\), with
\(0<\vartheta<1\). The inequalities
\begin{equation}
 \pi_k\mu_k^\top q_0(x)-\pi_j\mu_j^\top q_0(x)\ge\delta_0>0,
 \qquad x\in K_k,\quad j\ne k,
 \label{eq:cluster-condition}
\end{equation}
imply \eqref{eq:margin-conditions}, with
\(\gamma=\vartheta\delta_0\) and
\(\alpha=\vartheta(N-1)/N\). Indeed, for \(x\in K_k\),
\(a_k(x)-a_j(x)=\vartheta(\pi_k\mu_k-\pi_j\mu_j)^\top q_0(x)\).
At identity features and equal masses concentrated on distinct
equal-norm prototypes \(x_k\), the left side of
\eqref{eq:cluster-condition} is \(\|x_k-x_j\|^2/(2N)\).
By continuity, both margins persist on sufficiently small balls
about these prototypes under small changes in masses, conditional
feature means and network parameters and uniformly small posterior
perturbations.

\section{Noise warm-up versus direct head rescaling}
\label{sec:comparison}

\subsection{Comparing three laws with the same head contraction}

Consider \eqref{eq:resnet} with \(\phi=\tanh\), block widths \(d\),
and initial residual parameters
\begin{equation}
 U_{\ell,0}=0,\qquad V_{\ell,0}=\beta\Id_d,\qquad
 c_{\ell,0}=0,\qquad \beta>0.
 \label{eq:comparison-initialization}
\end{equation}
Then \(h_{\psi_0}(x)=x\) and \(\Sigma_Q=\Id_r\) for every standardized
law, yet \(D_{U_\ell}h_{\psi_0}(x)[B]=L^{-1}B\tanh(\beta x)\).

Write \(\mathsf S=[\mathsf S_W\ \mathsf S_b]\) for the feature and
bias blocks in \eqref{eq:initial-signal}. Assume a positive feature signal,
\begin{equation}
 s_W:=\E_{P_X}[(\mathsf S_WX)_{j_0(X)}]>0.
 \label{eq:feature-signal}
\end{equation}
Under \eqref{eq:margin-conditions}, balanced classes suffice.
Indeed, \(\E_{P_X}\eta(X)=u_N\) gives \(\mathsf S_b=0\), so
\(s_W=\E_{P_X}a_{j_0(X)}(X)\ge(N-1)\gamma/N\).

Let \(Q_{\mathrm G},Q_{\mathrm U},Q_{\mathrm{Rad}}\) be product laws
with respective one-dimensional marginals
\[
 \nu_{\mathrm G}=\mathcal N(0,1),\qquad
 \nu_{\mathrm U}=\mathrm{Unif}[-\sqrt3,\sqrt3],\qquad
 \nu_{\mathrm{Rad}}=\tfrac12(\delta_{-1}+\delta_1).
\]
By \eqref{eq:warm-expansion}, the three laws contract the head by
\(a_\tau=e^{-\tau/N}\) to first order. Direct rescaling applies this
factor to the initial weights and bias and skips warm-up, giving
\(\theta_T^{\mathrm{scaled}}=\Phi_T^P(a_\tau\varepsilon A,\psi_0)\).

\Needspace{12\baselineskip}
\begin{theorem}[Calibration after warm-up and direct head rescaling]
\label{thm:ordering}
Fix a finite architecture with \(\phi=\tanh\) and a warm-up time
\(\tau>0\). Assume compact task support, \cref{ass:regularity},
\eqref{eq:margin-conditions}, \eqref{eq:comparison-initialization}
and \eqref{eq:feature-signal}. There exists \(\beta_0>0\) such that
for each \(0<\beta<\beta_0\) there exists \(T_0(\beta)>0\) such that
for every \(0<T<T_0(\beta)\) and all sufficiently small
\(\varepsilon>0\),
\begin{equation}
 \E_A\Cal_P(\theta_T^{\mathrm{scaled}})
 \,{<}\,\E_A\Cal_P(\theta_T^{Q_{\mathrm G}})
 \,{<}\,\E_A\Cal_P(\theta_T^{Q_{\mathrm U}})
 \,{<}\,\E_A\Cal_P(\theta_T^{Q_{\mathrm{Rad}}})
 \,{<}\,\E_A\Cal_P(\theta_T^{\mathrm{base}}).
 \label{eq:law-ordering}
\end{equation}
For every \(A\) in the support of the head law, all five classifiers
predict \(j_0(x)\) for \(P_X\)-almost every \(x\) and have the accuracy
in \eqref{eq:unchanged-accuracy}.
\end{theorem}

For \(Q=\nu^{\otimes d}\) with symmetric unit-variance marginal, put
\[
 \rho_Q(\beta)=\E_{Z\sim\nu}[Z\tanh(\beta Z)],\qquad
 g_{T,\beta}=\sum_{\ell=0}^{L-1}
           \tr(\nabla_{U_\ell}\mathcal C_T(\bar\theta)).
\]
The derivative \(g_{T,\beta}\) corresponds to varying all initial
\(U_\ell\) simultaneously in direction \(\Id_d\).
By \eqref{eq:mean-displacement},
\begin{equation}
 (m_Q)_{U_\ell}
 =-\frac{\kappa}{2L}(1-e^{-2\tau/N})\rho_Q(\beta)\Id_d,
 \qquad (m_Q)_{V_\ell}=(m_Q)_{c_\ell}=0.
 \label{eq:comparison-displacement}
\end{equation}
The head terms cancel for any two such laws, leaving
\begin{equation}
 c_{T,\tau}(Q)-c_{T,\tau}(Q')
 =-\frac{\kappa}{2L}(1-e^{-2\tau/N})g_{T,\beta}
       [\rho_Q(\beta)-\rho_{Q'}(\beta)].
 \label{eq:law-coefficient-difference}
\end{equation}
For small \(\beta>0\) and then small \(T>0\), \cref{app:comparison}
gives \(g_{T,\beta}=-(2\beta T/N)s_W+O(\beta^3T)+O_\beta(T^2)<0\).
Thus displacement raises expected error relative to direct rescaling,
with a second-order cost proportional to \(\rho_Q(\beta)\).
Strict concavity of \(v\mapsto\sqrt v\tanh(\beta\sqrt v)\)
and convex order of the squared coordinates give
\begin{equation}
 \rho_{Q_{\mathrm G}}(\beta)
 <\rho_{Q_{\mathrm U}}(\beta)
 <\rho_{Q_{\mathrm{Rad}}}(\beta).
 \label{eq:activation-expectation-order}
\end{equation}
At fixed \(\beta,T,\varepsilon\) in \cref{thm:ordering}, the
ordering persists under small perturbations of the initial residual
parameters, the posterior in \(L^\infty(P_X)\) and the admissible
auxiliary laws in quadratic Wasserstein distance \(W_2\), with
\(P_X\), the head law and \(a_\tau\) fixed (\cref{app:comparison}).

\paragraph{Why the fourth moment enters.}
Write \(\mu_4(Q)=\E_{Z\sim\nu}Z^4\). The bounded fifth derivative of
\(\tanh\) and the finite sixth moments give
\(\rho_Q(\beta)=\beta-\mu_4(Q)\beta^3/3+O(\beta^5)\).
Divide \eqref{eq:law-coefficient-difference} by \(T\) and let
\(T\downarrow0\) at fixed \(\beta\). Using \eqref{eq:short-time-response}
and the expansion of \(g_{T,\beta}\) above, we obtain as \(\beta\downarrow0\)
\[
 \mathfrak c_\tau(Q)-\mathfrak c_\tau(Q')
 =-\frac{\kappa(1-a_\tau^2)s_W}{3LN}
   [\mu_4(Q)-\mu_4(Q')]\beta^4+O(\beta^6).
\]
The fourth moments are \(3,9/5,1\) for Gaussian, uniform and
Rademacher noise, respectively. This expansion of the short-time
coefficient does not give a joint rate in \(\beta,T,\varepsilon\).

\paragraph{A three-class example.}
Take \(d=L=2\) and \(\vartheta=3/4\) in the cluster model
of \cref{sec:improvement}. Give equal mass to the vertices of a
centered equilateral triangle of radius \(\sqrt2\).
Their pairwise inner products are \(-1\), hence \(\delta_0=1\)
in \eqref{eq:cluster-condition}. Thus \(\gamma=3/4\),
\(\alpha=s_*=s_W=1/2\) and \(\mathcal A_P=3/2\).
For \(R=P_X\) and each of the three auxiliary laws,
\(\mathcal Q_R=3\) and \(\mathcal J_R\le2\beta^2\), since
\(\|J_0(x)\|_{\Frob}^2=(d/L)\|\tanh(\beta x)\|^2\).
With \(\lambda=\Lambda=1\), \eqref{eq:initial-gap} gives
\(\Xi_Q\ge3/2-21\beta^2\). For \(\beta<1/\sqrt{14}\),
\cref{thm:improvement} guarantees improvement over the baseline
at short times. Ordering the three laws may require smaller \(\beta\).

\Needspace{12\baselineskip}
\subsection{Activation dependence and Gaussian nonoptimality}

\begin{proposition}[Cancellation for a linear odd part]
\label[proposition]{prop:activation}
Suppose \(U_{\ell,0}=0\), \(c_{\ell,0}=0\), with arbitrary fixed
\(V_{\ell,0}\), and
\(\phi(t)-\phi(-t)=2a_\phi t\). For any admissible standardized
auxiliary laws \(Q,Q'\) that are centrally symmetric
(\(X\overset{d}=-X\) under each law),
\begin{equation}
 c_{T,\tau}(Q)=c_{T,\tau}(Q')
 \label{eq:activation-cancellation}
\end{equation}
at fixed times for which \cref{thm:response} applies. If additionally
\(A\overset{d}=-A\) and \(\mathcal C_T\) is \(C^4\) near
\(\bar\theta\), then
\begin{equation}
 \E_A[\Cal_P(\theta_T^Q)-\Cal_P(\theta_T^{Q'})]
 =\varepsilon^4d_{T,\tau}(Q,Q')+o(\varepsilon^4)
 \label{eq:fourth-order}
\end{equation}
for a finite coefficient whose sign and nonvanishing are not asserted.
\end{proposition}

The smooth activation \(\phi(t)=t/(1+e^{-t})\) has \(a_\phi=1/2\).
ReLU has the same odd part but lacks the required smoothness.

For \(\tanh\), \(z\tanh(\beta z)\) is nonquadratic. We can lower
its expectation by redistributing Gaussian mass at fixed mean
and variance. Controlling the derivative of the remainder in
\eqref{eq:calibration-response} gives descent for the exact error.
\begin{corollary}[Local improvement over Gaussian warm-up]
\label[corollary]{cor:nonoptimal}
In the regime of \cref{thm:ordering}, there is an even function
\(f\in C_c^\infty(\R)\) with
\(\E_{\nu_{\mathrm G}}f(Z)=\E_{\nu_{\mathrm G}}[Z^2f(Z)]=0\)
such that, for
\(Q_t=((1+tf)\nu_{\mathrm G})^{\otimes d}\), with
\(|t|<\|f\|_\infty^{-1}\),
\begin{equation}
 \left.\frac{\dd}{\dd t}\E_A\Cal_P(\theta_T^{Q_t})\right|_{t=0}<0
 \label{eq:actual-local-improvement}
\end{equation}
for every sufficiently small fixed \(\varepsilon>0\).
The laws \(Q_t\) have smooth positive densities, mean zero, and
covariance \(\Id_d\), and \(W_2(Q_t,Q_{\mathrm G})\to0\) as \(t\to0\).
\end{corollary}

\section{Sensitivity of the response to the auxiliary law}
\label{sec:distribution}

We now vary \(Q\) while fixing \(P,\psi_0,T,\tau\) and the head law.
The linear growth bounds on \(q_0,J_0\) make
\eqref{eq:two-moment-response} finite for every \(Q\) with finite
second moment. Its interpretation as a flow expansion requires
\cref{ass:regularity}.

For symmetric \(r\times r\) matrices \(\Sigma,C\), define
\begin{align}
 \mathcal D_s^\Sigma[C]
 &=\int_0^{2s/N}e^{-u\Sigma}C e^{-(2s/N-u)\Sigma}\dd u,
 \notag\\
 F_Q&=\int_0^\tau e^{-2s\Sigma_Q/N}\dd s,\notag\\
 Z_{Q,T}&=\frac{\kappa}{N}\int_0^\tau
       \mathcal D_s^{\Sigma_Q}[\mathsf B_{Q,T}]\dd s
       -\frac{\sigma_A^2}{2}\mathcal D_\tau^{\Sigma_Q}[\mathsf K_T],
 \notag\\
 \chi_{Q,T}(x)&=q_0(x)^\top Z_{Q,T}q_0(x)
       -\frac{\kappa}{N}w_T(x)^\top F_Qq_0(x).
 \label{eq:influence}
\end{align}
Varying \(\Sigma_Q\) in the matrix exponentials gives the first term
of \(\chi_{Q,T}\), and varying \(\mathsf B_{Q,T}\) gives the second.
Both grow at most quadratically, so \(\chi_{Q_{\mathrm G},T}\in L^2(Q_{\mathrm G})\).
\Needspace{9\baselineskip}
\begin{proposition}[First variation]
\label[proposition]{prop:variation}
For a signed measure \(\nu\) with
\(\int(\|q_0\|^2+\|q_0\|\|w_T\|)\dd|\nu|<\infty\), along
an admissible probability path \(Q+t\nu\),
\begin{equation}
 \left.\frac{\dd}{\dd t}c_{T,\tau}(Q+t\nu)\right|_{t=0}
 =\int\chi_{Q,T}(x)\,\nu(\dd x).
 \label{eq:first-variation}
\end{equation}
The derivative is one-sided if the path is admissible for only one
sign of \(t\).
\end{proposition}

\begin{theorem}[Moment-constrained Gaussian stationarity]
\label{thm:stationarity}
Suppose \(\chi_{Q_{\mathrm G},T}\in L^2(Q_{\mathrm G})\). If
\(Q_{\mathrm G}=\mathcal N(0,\Id_d)\) locally minimizes
\(c_{T,\tau}\), in \(W_2\), among admissible laws with mean zero
and covariance \(\Id_d\), then
\begin{equation}
 \chi_{Q_{\mathrm G},T}(x)=a+b^\top x+x^\top Cx
 \quad Q_{\mathrm G}\text{-a.e.}
 \label{eq:quadratic-influence}
\end{equation}
for some \(a\in\R\), \(b\in\R^d\), and symmetric
\(C\in\R^{d\times d}\).
If \(\chi_{Q_{\mathrm G},T}\) has no such representation, there are
standardized laws with smooth positive densities arbitrarily close
to \(Q_{\mathrm G}\) in \(W_2\) with strictly smaller response coefficient.
\end{theorem}

\Cref{thm:stationarity} concerns the coefficient. The conclusion for
the exact error in \cref{cor:nonoptimal} uses a separate bound on
the derivative of the remainder.

\begin{proposition}[Wasserstein stability]
\label[proposition]{prop:stability}
If \(q_0,w_T\) are globally Lipschitz, then
\(Q\mapsto c_{T,\tau}(Q)\) is \(W_2\)-Lipschitz on classes with
a common second-moment bound. Alternatively, suppose \(q_0\) is
globally Lipschitz and
\[
 \|q_0(x)\|+\|w_T(x)\|\le C(1+\|x\|),\qquad
 \|D_xw_T(x)\|_{\op}\le C(1+\|x\|).
\]
Then the same conclusion holds on classes with a common fourth-moment
bound. The latter feature bounds hold for the finite residual
network in \eqref{eq:resnet} under \cref{ass:regularity}.
\end{proposition}

For short warm-up the leading dependence on \(Q\) is linear.
As \(\tau\downarrow0\), \eqref{eq:two-moment-response} gives
\begin{equation}
 c_{T,\tau}(Q)
 =-\frac{\tau}{N}\E_Q
 [\sigma_A^2q_0^\top\mathsf K_Tq_0+\kappa w_T^\top q_0]
 +O(\tau^2).
 \label{eq:short-warm}
\end{equation}

\Needspace{16\baselineskip}
\section{Discussion}
\label{sec:discussion}

For the three laws in \cref{thm:ordering}, the second-order
cost of warm-up relative to rescaling factors into a common
multiple of \(-g_{T,\beta}\) and the noise moment \(\rho_Q(\beta)\).
The moment ordering in
\eqref{eq:activation-expectation-order} holds for every \(\beta>0\).
Extending the error ordering to longer supervised times requires
control of \(g_{T,\beta}\) and local regularity of \(\mathcal C_T\).
Improvement over the original baseline also depends on the head term.

Two distinct scales enter the fourth-order calculations.
For \(\tanh\), the short-time coefficients first differ at order
\(\beta^4\). For an activation with a linear odd part, under the
additional symmetry and smoothness in \cref{prop:activation},
the first possible difference in expected error is of order
\(\varepsilon^4\). Its sign and nonvanishing remain open.

The uniform score margin restricts the task geometry. Continuity
extends the almost-sure lower bound on the gap between the two
largest scores to the support of \(P_X\). The maximizer is locally
constant there and hence constant on each connected component.
Allowing decision boundaries within a component would require
controlling the contribution of inputs with small score gaps.

The depth bound uses \(1/L\) residual scaling and unit block learning
rates. The population flows omit sampling fluctuations, stochastic
updates, batch normalization and optimizer state.

\paragraph{Use of AI tools.}
OpenAI Codex assisted with checking proofs, revising the exposition
and preparing the \LaTeX{} source.

\appendix

\section{Warm-up and supervised response}
\label[appendix]{app:response}

\subsection{Proof of \texorpdfstring{\cref{prop:warm-expansion}}{the warm-up expansion}}

The state \(\bar\theta\) is stationary under warm-up. The \(C^4\)
dependence on initial conditions gives a Taylor expansion in
\(\varepsilon\) with uniform \(O(|\varepsilon|^3)\) remainder through
order two on the compact set of times and head directions. For
centered logits,
\[
 \softmax(z)-u_N=\frac zN+\frac1{2N}\Pi_N(z^{\odot2})+O(\|z\|^3),
\]
where \(z^{\odot2}\) denotes coordinatewise squaring.
In \eqref{eq:warm-flow} the residual field is \(O(\|H\|_{\Frob}^2)\)
near \(\bar\theta\), and the head field vanishes at \(H=0\) for every \(\psi\).
Thus the linear head equation is \(\dot H^{(1)}=-H^{(1)}\Sigma_Q/N\),
with solution \(AE_Q(s)\), and the displacement of \(\psi\) first
affects the head at order three. Variation of constants gives
\begin{equation}
 B_{Q,s}(A)=-\frac1{2N}\int_0^s
  \E_Q\!\left[
   \Pi_N\bigl((AE_Q(v)q_0)^{\odot2}\bigr)q_0^\top\right]
  E_Q(s-v)\dd v.
 \label{eq:app-second-head-coefficient}
\end{equation}
Multiplying the linear terms of \(H_s^\top\) and \(p_{\theta_s}-u_N\) gives
\begin{equation}
 \xi_{Q,s}(A)
 =-\frac1N\int_0^s
  \E_Q\!\left[J_0(X)^\top E_Q(v)A^\top A E_Q(v)q_0(X)\right]
  \dd v.
 \label{eq:app-feature-coefficient}
\end{equation}
The derivative envelopes in \cref{ass:regularity} and bounded \(A\)
justify differentiation and averaging inside these integrals.
For \(y\in\R^r\), row symmetry gives
\(\E_A\Pi_N((Ay)^{\odot2})=0\), so \(\E_A B_{Q,s}=0\).
Substituting \(\E_A A^\top A=\kappa\Id_r\) into
\eqref{eq:app-feature-coefficient} proves \eqref{eq:mean-displacement}.
\subsection{Proof of \texorpdfstring{\cref{thm:response}}{the response theorem}}

Expand \(\mathcal C_T\) at \(\bar\theta\) for both starting states
in \eqref{eq:training-protocol}. The linear head terms vanish on
averaging since \(\E_A A=\E_A B_{Q,\tau}=0\). Mixed terms are
\(O(\varepsilon^3)\) by \eqref{eq:warm-expansion}, uniformly over
the head support. The residual term at order two is \(g_T^\top m_Q\).

For any \(\Omega\succeq0\), the coordinates of \(A\Omega^{1/2}\)
in the basis \(v_ae_\alpha^\top\) have covariance
\(\sigma_A^2\mathbf1_{\{a=b\}}\Omega_{\alpha\beta}\) by
\eqref{eq:initial-covariance}. Hence
\[
 \E_A D^2_{HH}\mathcal C_T(\bar\theta)
 [A\Omega^{1/2},A\Omega^{1/2}]
 =\sigma_A^2\tr(\mathsf K_T\Omega).
\]
Taking the difference for \(\Omega=E_Q(\tau)^2\) and
\(\Omega=\Id_r\) gives
\begin{equation}
 c_{T,\tau}(Q)
 =-\frac{\sigma_A^2}{2}\tr(\mathsf K_TD_Q)+g_T^\top m_Q.
 \label{eq:app-averaged-response}
\end{equation}
By \eqref{eq:mean-displacement}, \(w_T=J_0g_T\) and symmetry of
\(E_Q(s)^2\), the second term is
\[
 g_T^\top m_Q
 =-\frac{\kappa}{N}\int_0^\tau\E_Q[w_T^\top E_Q(s)^2q_0]\dd s
 =-\frac{\kappa}{N}\int_0^\tau\tr(E_Q(s)^2\mathsf B_{Q,T})\dd s,
\]
which proves \eqref{eq:two-moment-response}.
\section{Calibration improvement at short supervised times}
\label[appendix]{app:improvement}

\begin{proof}[Proof of \cref{thm:improvement}]
\textit{Step 1. Fixed predictions and the calibration identity.}
At \(\bar\theta\) the supervised field is \((\mathsf S,0)\).
Smooth dependence on the initial state and compact task support
give, for small \(T\) and perturbations \(v\),
\[
 \sup_{x\in\operatorname{supp}P_X}
 \|z_{\Phi_T^P(\bar\theta+v)}(x)-Ta(x)\|
 \le C(T^2+\|v\|).
\]
Choose \(T_0,b>0\) with \(2C(T_0+b)<\gamma\).
For \(0<T\le T_0\) and \(\|v\|\le bT\), the predicted class is
\(j_0(x)\) almost surely. Both starting states for supervised training
lie in this ball when \(|\varepsilon|\le cT\), for small enough \(c\),
by \cref{prop:warm-expansion} and boundedness of \(A\).
Throughout the ball, confidence is \(N^{-1}+O(T)\). Decreasing \(T_0\)
if necessary, the posterior margin gives, for
\(\theta_T=\Phi_T^P(\bar\theta+v)\),
\[
 \eta_{j_0(x)}(x)-p_{\theta_T,j_0(x)}(x)\ge\alpha/2.
\]
Since \(\E_P[I_{\theta_T}\mid X]=\eta_{j_0(X)}(X)\), the tower
property preserves this lower bound upon conditioning on confidence.
Consequently
\begin{equation}
 \Cal_P(\theta_T)=\E_{P_X}\eta_{j_0(X)}(X)-F(\theta_T),
 \qquad F(\theta)=\E_{P_X}p_{\theta,j_0(X)}(X),
 \label{eq:app-fixed-calibration}
\end{equation}
which proves \eqref{eq:unchanged-accuracy} and gives \(\mathcal C_T\in C^4\)
on the open ball for each such \(T>0\). The fixed-class function \(F\)
is smooth even at the tie at \(T=0\).

\textit{Step 2. The coefficient of confidence growth.}
Write \(\mathsf J(z)=\diag(p)-pp^\top\), with \(p=\softmax z\),
for the softmax Jacobian.
Let \(X,X'\) be independent with law \(P_X\). At \(\theta=(H,\psi)\),
differentiation along the supervised flow gives
\begin{align}
 \mathcal G(\theta)
 &:=\left.\frac{\dd}{\dd t}F(\Phi_t^P(\theta))\right|_{t=0}\notag\\
 &=\E_{X,X'}\bigl[e_{j_0(X)}^\top\mathsf J(Hq_\psi(X))
 \{q_\psi(X)^\top q_\psi(X')\Id_N\notag\\[-2pt]
 &\hspace{21mm}+H D_\psi q_\psi(X)(D_\psi q_\psi(X'))^\top H^\top\}
 (\eta(X')-p_\theta(X'))\bigr].
 \label{eq:app-confidence-growth}
\end{align}
In particular, \(\mathcal G(0,\psi)=\mathcal S(\psi)/N\).

For \(\Omega\succeq0\), write \(A_\Omega=A\Omega^{1/2}\).
For fixed inputs \(x,x'\),
row-permutation invariance and the initialization covariance imply
\begin{align}
 \E_A\mathsf J(\varepsilon A_\Omega q_0(x))
 &=\frac{\Pi_N}{N}
   -\frac{\varepsilon^2\sigma_A^2}{N^2}
             (q_0(x)^\top\Omega q_0(x))\Pi_N+O(\varepsilon^3),
       \notag\\
 \E_A[A_\Omega J_0(x)J_0(x')^\top A_\Omega^\top]
 &=\sigma_A^2\tr(\Omega J_0(x)J_0(x')^\top)\Pi_N.
 \label{eq:app-class-contractions}
\end{align}
By row-permutation invariance, the first expectation is a scalar
multiple of \(\Pi_N\). For \(p=\softmax(\varepsilon A_\Omega q_0(x))\),
its trace is \(1-\E_A\|p\|^2\). Since \(\|p\|^2=1/N+\|p-u_N\|^2\),
the quadratic term in \(\E_A\|p\|^2\) is
\(\varepsilon^2\kappa q_0(x)^\top\Omega q_0(x)/N^2\),
and \(\tr\Pi_N=N-1\). The second identity follows by contracting
\eqref{eq:initial-covariance} with
\(\Omega^{1/2}J_0(x)J_0(x')^\top\Omega^{1/2}\).
In \eqref{eq:app-confidence-growth} write
\(\eta(X')-p_\theta(X')=s(X')-(p_\theta(X')-u_N)\).
The contribution from \(p_\theta(X')-u_N\) has zero expectation over
\(A\) at \(\theta=(\varepsilon A_\Omega,\psi_0)\). Before projection
onto \(e_{j_0(X)}\), its class vector is equivariant under row
permutations of \(A\) and has zero sum.
It follows that
\begin{align}
 \E_A\mathcal G(\varepsilon A_\Omega,\psi_0)
 &=\frac{\mathcal S(\psi_0)}{N}
 -\frac{\varepsilon^2\sigma_A^2}{N^2}
       \E_{P_X}[(q_0^\top\Omega q_0)a_{j_0(X)}(X)]\notag\\
 &\quad+\frac{\varepsilon^2\sigma_A^2}{N}
       \E_{X,X'}[s_{j_0(X)}(X')
                \tr(\Omega J_0(X)J_0(X')^\top)]
       +O(\varepsilon^3).
 \label{eq:app-growth-expansion}
\end{align}
By \eqref{eq:warm-expansion}, warm-up replaces \(\Omega=\Id_r\) by
\(E_Q(\tau)^2=\Id_r-D_Q\). The quadratic head correction has zero
mean and the residual correction adds
\(\varepsilon^2D\mathcal S(\psi_0)[m_Q]/N\). Thus the change in
expected confidence growth is
\(-\varepsilon^2\mathfrak c_\tau(Q)+O(\varepsilon^3)\), with
\(\mathfrak c_\tau(Q)\) as in \eqref{eq:short-time-coefficient}.

\textit{Step 3. A uniform remainder.}
Set
\[
 \Delta_F(T,\varepsilon)=\E_A\bigl[
 F(\Phi_T^P(\Psi_\tau^Q(\varepsilon A,\psi_0)))
 -F(\Phi_T^P(\varepsilon A,\psi_0))\bigr].
\]
The warm-up flow is equivariant under class permutations. Thus each expected
class probability is \(1/N\) immediately after warm-up, including when
the representation depends on \(A\). Hence
\[
 \Delta_F(0,\varepsilon)=0,\qquad
 \Delta_F(T,0)=\partial_\varepsilon\Delta_F(T,0)=0.
\]
The last equality uses \(\E_A A=0\) and the linear first variation of
each flow. The \(C^4\) dependence of the flows and compactness of the
task and initialization supports permit differentiating under the
expectations. Step~2 gives
\(\partial_\varepsilon^2\partial_T\Delta_F(0,0)=-2\mathfrak c_\tau(Q)\).
The mixed derivative at \((t,u)\) differs from this value by
\(O(t+|u|)\). For positive \(T,\varepsilon\), Taylor's formula yields
\[
 \Delta_F(T,\varepsilon)
 =\int_0^T\int_0^\varepsilon
     (\varepsilon-u)\partial_\varepsilon^2\partial_T\Delta_F(t,u)
        \dd u\dd t
 =-\varepsilon^2T\mathfrak c_\tau(Q)
      +O(\varepsilon^2T^2+\varepsilon^3T).
\]
Since the expected calibration error difference is \(-\Delta_F\) in the sector of
Step~1, this proves \eqref{eq:short-time-response}. Dividing by
\(\varepsilon^2\) and sending \(\varepsilon\) to zero at fixed \(T>0\)
in that sector gives \(c_{T,\tau}(Q)=T\mathfrak c_\tau(Q)+O(T^2)\)
by \cref{thm:response}.

\textit{Step 4. The sufficient inequality.}
Put \(f_\tau(t)=1-e^{-2\tau t/N}\). The Cauchy--Schwarz inequality gives
\begin{align*}
 \bigl|\E_{X,X'}[s_{j_0(X)}(X')
       \tr(D_QJ_0(X)J_0(X')^\top)]\bigr|
 &\le s_*\|D_Q\|_{\op}\mathcal J_{P_X},\\
 \|D\mathcal S(\psi_0)\|
 &\le2s_*\sqrt{\mathcal J_{P_X}\mathcal Q_{P_X}},\\
 \|m_Q\|
 &\le\frac{\kappa}{2\lambda}f_\tau(\lambda)
             \sqrt{\mathcal J_Q\mathcal Q_Q}.
\end{align*}
For the last bound use \(\|E_Q(s)^2\|_{\op}\le e^{-2s\lambda/N}\)
in \eqref{eq:mean-displacement}. Centering and the score margin give
\(a_{j_0(x)}(x)\ge(N-1)\gamma/N\). Thus \(D_Q\succeq
f_\tau(\lambda)\Id_r\) bounds the first expectation in
\eqref{eq:short-time-coefficient} below by \(f_\tau(\lambda)\mathcal A_P\).
Since \(f_\tau(t)/t\) decreases, \(\|D_Q\|_{\op}\le
(\Lambda/\lambda)f_\tau(\lambda)\). Using \(\kappa=(N-1)\sigma_A^2\)
gives
\[
 \mathfrak c_\tau(Q)
 \le-\frac{\sigma_A^2}{N^2}f_\tau(\lambda)\Xi_Q.
\]
If \(\Xi_Q>0\), decreasing \(T_0,c\) absorbs the remainder into
half this strict bound.
\end{proof}

\section{Residual coefficient estimates}
\label[appendix]{app:coefficients}

The estimates in this section are evaluated at \(\psi_0\). Assume
\[
 m_\ell\le m_*,\qquad
 \|U_\ell\|_{\Frob}\le M_U,\quad \|V_\ell\|_{\op}\le M_V,
 \quad \|c_\ell\|\le M_c,
 \qquad L_\phi=\|\phi'\|_\infty.
\]
Define
\begin{align*}
 \omega&=L_\phi M_U M_V,&
 u_*&=L_\phi M_c+\sqrt{m_*}|\phi(0)|,\\
 C_h&=e^\omega\sqrt{1+M_U^2u_*^2},&
 C_q^2&=C_h^2+1,\\
 C_J^2&=e^{2\omega}\left\{
 d(L_\phi M_VC_h+u_*)^2
 +L_\phi^2M_U^2(C_h^2+1)\right\}.&&
\end{align*}
\begin{proof}[Proof of \cref{cor:depth}]
The residual recursion gives
\[
 \|h_{\ell+1}(x)\|
 \le(1+\omega/L)\|h_\ell(x)\|+M_Uu_*/L,
 \qquad
 \|h_\ell(x)\|\le e^\omega(\|x\|+M_Uu_*)
                   \le C_h\sqrt{1+\|x\|^2}.
\]
Every downstream spatial Jacobian has operator norm at most \(e^\omega\).
For \(b_\ell=(U_\ell,V_\ell,c_\ell)\), differentiating one block gives
\[
 \|D_{b_\ell}h_L\|_{\Frob}^2\le\frac{e^{2\omega}}{L^2}
 \left[d\|\phi(V_\ell h_\ell+c_\ell)\|^2
       +M_U^2L_\phi^2(\|h_\ell\|^2+1)\right].
\]
The first term sums over the \(d\) rows of \(U_\ell\), and the
second bounds the derivatives in \(V_\ell,c_\ell\). Using
\(\|\phi(V_\ell h_\ell+c_\ell)\|\le L_\phi M_V\|h_\ell\|+u_*\)
and summing over \(\ell\) yields \eqref{eq:depth-bounds}.
Since the augmented feature has norm at least one and
\(a_{j_0(X)}(X)\ge(N-1)\gamma/N\) almost surely,
\[
 \Xi_Q\ge\frac{N-1}{N}\gamma
 -\frac{Ns_*C_J^2M_2(P_X)}{\lambda L}
       \{\Lambda+(N-1)C_q^2M_2(Q)\}.
\]

For the Gaussian assertion, take any \(\delta<1\) and \(M_h\)
satisfying the bounds in \cref{cor:depth}. For \(X\sim Q_{\mathrm G}\),
put \(\mu=\E_{Q_{\mathrm G}}h_{\psi_0}(X)\) and
\(B=\E_{Q_{\mathrm G}}Dh_{\psi_0}(X)\). Linear growth and bounded
spatial derivatives justify Gaussian integration by parts, giving
\(\E_{Q_{\mathrm G}}[(h_{\psi_0}(X)-\mu)X^\top]=B\). Consequently
\[
 \Cov_{Q_{\mathrm G}}(h_{\psi_0})
 =BB^\top+
   \E_{Q_{\mathrm G}}[(h_{\psi_0}-\mu-BX)(h_{\psi_0}-\mu-BX)^\top]
 \succeq(1-\delta)^2\Id_d.
\]
The last inequality uses \(\|B-\Id_d\|_{\op}\le\delta\).
For \(v\in\R^d,t\in\R\),
\begin{align*}
 \E_{Q_{\mathrm G}}(v^\top h_{\psi_0}+t)^2
 &\ge(1-\delta)^2\|v\|^2+(v^\top\mu+t)^2\\
 &\ge\frac{(1-\delta)^2}{(1+\|\mu\|)^2}
                   (\|v\|^2+t^2).
\end{align*}
Indeed the inverse of \((v,t)\mapsto(v,t+\mu^\top v)\) has norm
at most \(1+\|\mu\|\). Since \(\|\mu\|\le M_h\) and
\(\|\Sigma_{Q_{\mathrm G}}\|_{\op}\le\tr\Sigma_{Q_{\mathrm G}}
\le C_q^2(1+d)\), this proves \eqref{eq:gaussian-moment-bounds}.

In particular, expanding the product of spatial block Jacobians gives
\(\sup_x\|Dh_{\psi_0}(x)-\Id_d\|_{\op}
\le(1+\omega/L)^L-1\le e^\omega-1\).
The bound on \(\|h_L\|\) gives \(\|\mu\|\le C_h\sqrt{1+d}\).
Thus for \(\omega<\log 2\) one can take \(\delta=e^\omega-1\)
and \(M_h=C_h\sqrt{1+d}\) in \eqref{eq:gaussian-moment-bounds}.
\end{proof}

\section{Comparisons of auxiliary laws}
\label[appendix]{app:comparison}

\begin{proof}[Proof of \cref{thm:ordering}]
At \eqref{eq:comparison-initialization}, only the \(U_\ell\)
derivatives of \(h_{\psi_0}\) can be nonzero. Summing their squared
Frobenius norms gives
\[
 \|J_0(x)\|_{\Frob}^2=\frac dL\|\tanh(\beta x)\|^2
                    \le\frac{d\beta^2}{L}\|x\|^2.
\]
Since \(\Sigma_Q=\Id_r\) and \(\mathcal A_P>0\) is independent
of \(\beta\), \eqref{eq:initial-gap} with \(\lambda=\Lambda=1\)
gives \(\Xi_Q=\mathcal A_P-O(\beta^2/L)>0\) for all three laws when
\(\beta>0\) is small. By \cref{thm:improvement}, all three warm-ups
improve on the baseline and preserve \(j_0(x)\) almost surely for
each supported head at short times and sufficiently small
\(\varepsilon\). Since \(a_\tau<1\), the rescaled head also lies
in the ball of Step~1 in \cref{app:improvement}.

Independence and symmetry give
\(\E_Q[X\tanh(\beta X)^\top]=\rho_Q(\beta)\Id_d\), proving
\eqref{eq:comparison-displacement} by \eqref{eq:mean-displacement}.
The head terms in \eqref{eq:app-averaged-response} cancel, giving
\eqref{eq:law-coefficient-difference}.

If all \(U_\ell\) vary in direction \(\Id_d\), the derivative of
\(h_\psi(x)\) at \(\psi_0\) is \(\tanh(\beta x)\).
Keeping \(P,j_0\) fixed, differentiate \eqref{eq:app-fixed-calibration}
and expand the resulting smooth function of \(T\) at zero. For
independent \(X,X'\sim P_X\), this gives
\begin{align*}
 g_{T,\beta}
 &=-\frac{T}{N}\E_{X,X'}\bigl[s_{j_0(X)}(X')
       \{\tanh(\beta X)^\top X'+X^\top\tanh(\beta X')\}\bigr]
       +O_\beta(T^2)\\
 &=-\frac{2\beta T}{N}s_W+O(\beta^3T)+O_\beta(T^2)<0,
\end{align*}
by \eqref{eq:feature-signal} for small \(\beta>0\) followed by small \(T>0\).

For \(f_\beta(v)=\sqrt v\tanh(\beta\sqrt v)\) and \(z=\beta\sqrt v>0\),
\[
 4v^{3/2}f_\beta''(v)
 =z\operatorname{sech}^2z-\tanh z
       -2z^2\operatorname{sech}^2z\tanh z<0.
\]
Indeed, \(\tanh z-z\operatorname{sech}^2z\) increases strictly
from zero, and \(f_\beta''(0)=-2\beta^3/3\).
For \(Z_{\mathrm G}\sim\nu_{\mathrm G}\), \(Z_{\mathrm U}\sim\nu_{\mathrm U}\),
let \(D\) be the difference of the distribution functions of
\(Z_{\mathrm G}^2\) and \(Z_{\mathrm U}^2\), in that order. On \(0<v<3\),
\(D(v)=2\Phi_{\mathrm{std}}(\sqrt v)-1-\sqrt{v/3}\), where
\(\Phi_{\mathrm{std}}\) is the standard normal distribution function
with density \(\varphi_{\mathrm{std}}\). Then
\(D'(v)=\{\varphi_{\mathrm{std}}(\sqrt v)-1/(2\sqrt3)\}/\sqrt v\)
changes sign once on \((0,3)\), from positive to negative. Since \(D(3)<0\)
and \(D(v)<0\) for \(v>3\), there is exactly one crossing \(v_*>0\).
Equal means give \(\int_0^\infty D(t)\dd t=0\), so
\(\int_0^tD(v)\dd v>0\) for all \(t>0\). This is the convex order
\(Z_{\mathrm U}^2\le_{\mathrm{cx}} Z_{\mathrm G}^2\).
Using \(0\le f_\beta'\le\beta\) to integrate against the survival
functions gives
\[
 \rho_{Q_{\mathrm U}}(\beta)-\rho_{Q_{\mathrm G}}(\beta)
 =\int_0^\infty [f_\beta'(t)-f_\beta'(v_*)]D(t)\dd t>0,
\]
since \(f_\beta'\) strictly decreases. Strict Jensen for
\(Z_{\mathrm U}^2\) gives \(\rho_{Q_{\mathrm U}}(\beta)<f_\beta(1)
=\rho_{Q_{\mathrm{Rad}}}(\beta)\).

For the rescaled start and each warm-up, the first-order head is
\(a_\tau\varepsilon A\) and the second-order head correction has
mean zero by \eqref{eq:warm-expansion}. Thus the Hessian terms in
the derivation of \eqref{eq:app-averaged-response} cancel, leaving
\[
 \E_A[\Cal_P(\theta_T^Q)-\Cal_P(\theta_T^{\mathrm{scaled}})]
 =\varepsilon^2 g_T^\top m_Q+O_{\beta,T}(\varepsilon^3),
 \qquad
 g_T^\top m_Q=-\frac{\kappa(1-a_\tau^2)}{2L}g_{T,\beta}\rho_Q(\beta).
\]
Since \(g_{T,\beta}<0\) and \(\rho_Q(\beta)>0\), the coefficient
is positive and strictly increasing in \(\rho_Q(\beta)\). Together with the baseline
comparison this proves \eqref{eq:law-ordering} for sufficiently
small \(\varepsilon>0\).
\end{proof}

\paragraph{Residual motion during supervision.}
At \(\bar\theta\) the residual velocity vanishes, but
\[
 \ddot U_\ell(0)
 =\frac1L\E_{P_X}[\mathsf S_W^\top s(X)\tanh(\beta X)^\top]
 =\frac\beta L\mathsf S_W^\top\mathsf S_W+O(\beta^3/L),
\]
which is nonzero for small \(\beta>0\) because \(s_W>0\) implies
\(\mathsf S_W\ne0\).

\paragraph{Persistence of the strict ordering.}
On a compact neighborhood of the trajectories, the continuous
warm-up gradients are bounded by \(C(1+\|x\|)\).
Under \(W_2\) convergence, bounded second moments control the
tails uniformly. A continuous cutoff and a finite parameter net give
uniform field convergence by weak convergence. Compact task support
gives the same conclusion for \(L^\infty(P_X)\) changes of the
posterior. The rescaled start is continuous in \(\psi_0\).
Gronwall's inequality up to first exit, using the original
fields' Lipschitz constants, gives uniform trajectory convergence
over the head support and precludes exit. The strict margins in
Step~1 of \cref{app:improvement} persist, so
\eqref{eq:app-fixed-calibration} gives continuity of the expected
errors at the fixed positive parameters.

\begin{proof}[Proof of \cref{cor:nonoptimal}]
The even function \(w(z)=z\tanh(\beta z)\) grows like \(|z|\)
and hence is not quadratic. Apply \cref{app:moment-test} with
\(d=1\) and take the even part of the test function. This preserves
its even moments and pairing with \(w\), giving \(f\in C_c^\infty(\R)\)
with
\begin{equation}
 \E_{\nu_{\mathrm G}}f(Z)=\E_{\nu_{\mathrm G}}[Z^2f(Z)]=0,
 \qquad I_\beta:=\E_{\nu_{\mathrm G}}[w(Z)f(Z)]<0.
 \label{eq:app-feasible-tilt}
\end{equation}
For \(|t|<\|f\|_\infty^{-1}\), the law
\(\nu_t=(1+tf)\nu_{\mathrm G}\) has a smooth positive density,
mean zero and unit variance. By \eqref{eq:tilt-wasserstein-proof},
\(W_2(Q_t,Q_{\mathrm G})^2\le d\,W_2(\nu_t,\nu_{\mathrm G})^2\to0\)
for \(Q_t=\nu_t^{\otimes d}\). In \eqref{eq:law-coefficient-difference}
we have \(\rho_{Q_t}(\beta)=\rho_{Q_{\mathrm G}}(\beta)+tI_\beta\).

Fix \(0<t_0<\|f\|_\infty^{-1}\). For \(|t|\le t_0\) the product
density ratios and their derivatives are bounded. Gaussian moments
dominate the parameter derivatives on compact sets, so the warm-up
flow is jointly \(C^4\) in \(t\) and the initial state. It fixes
\(\bar\theta\) for all \(t\). For small \(|\varepsilon|\) its endpoints
therefore lie uniformly in the ball of Step~1 in \cref{app:improvement},
where \eqref{eq:app-fixed-calibration} applies. The composed error
has bounded \(\partial_t\partial_\varepsilon^3\) on this compact
range of \(t\) and heads. Taylor expansion of its \(t\)-derivative
under the expectation gives
\[
 \left.\partial_t\E_A\Cal_P(\theta_T^{Q_t})\right|_{t=0}
 =-\varepsilon^2\frac{\kappa}{2L}(1-e^{-2\tau/N})
       g_{T,\beta}I_\beta+O(\varepsilon^3)<0
\]
for every sufficiently small fixed positive \(\varepsilon\).
\end{proof}

\section{Proofs for perturbations of the auxiliary law}
\label[appendix]{app:distribution}

\subsection{First variation}

\begin{proof}[Proof of \cref{prop:variation}]
By Duhamel's formula, \(D_\Sigma e^{-2s\Sigma/N}[D]=
-\mathcal D_s^\Sigma[D]\). Cyclicity and \(u\mapsto 2s/N-u\)
give self-adjointness for the trace pairing. The moment hypothesis
makes \(\delta\Sigma=\int q_0q_0^\top\dd\nu\) and
\(\delta\mathsf B=\int\sym(q_0w_T^\top)\dd\nu\) finite.
Bounded derivatives of the exponential on the compact parameter
range justify differentiating \eqref{eq:two-moment-response}, giving
\[
 \left.\partial_t c_{T,\tau}(Q+t\nu)\right|_{t=0}
 =\tr(Z_{Q,T}\delta\Sigma)-\frac{\kappa}{N}\tr(F_Q\delta\mathsf B)
 =\int\chi_{Q,T}(x)\,\nu(\dd x).
\]
\end{proof}

\subsection{Gaussian stationarity under moment constraints}
\label{app:moment-test}

Let \(G=\mathcal N(0,\Id_d)\), let \(p_1,\ldots,p_m\) be a basis
of the polynomials of degree at most two, and put
\(Mf=(\int p_i f\dd G)_{i=1}^m\) on \(C_c^\infty(\R^d)\).
For \(w\in L^2(G)\), if \(f\mapsto\int wf\dd G\) vanishes on
\(\ker M\), it factors through \(M\). Extending the resulting linear
functional on \(\operatorname{im}M\) to \(\R^m\) gives
\(\int(w-\sum_i a_i p_i)f\dd G=0\) for all test functions, hence
\(w=\sum_i a_i p_i\) \(G\)-almost everywhere. Otherwise some
\(f\in\ker M\) satisfies \(\int wf\dd G<0\) after a sign change.

For any \(f\in\ker M\), \(G_t=(1+tf)G\) is standardized with smooth
positive density for sufficiently small \(|t|\). Coupling the common
mass identically and the remaining parts arbitrarily gives
\begin{equation}
 W_2(G_t,G)^2
 \le 2|t|\int\norm x^2|f(x)|G(\dd x)
 \longrightarrow0.
 \label{eq:tilt-wasserstein-proof}
\end{equation}

\begin{proof}[Proof of \cref{thm:stationarity}]
Apply the preceding argument to \(w=\chi_{G,T}\). If
\eqref{eq:quadratic-influence} fails, the resulting \(G_t\) are
admissible and \cref{prop:variation} gives
\[
 c_{T,\tau}(G_t)-c_{T,\tau}(G)
 =t\int\chi_{G,T} f\dd G+o(t)<0
\]
for small \(t>0\). By \eqref{eq:tilt-wasserstein-proof} this
precludes local optimality in \(W_2\).
\end{proof}

\subsection{Wasserstein stability}

\begin{proof}[Proof of \cref{prop:stability}]
The matrices \(S_{Q,s}=e^{-2s\Sigma_Q/N}\) are contractions.
Duhamel's formula along the positive semidefinite segment gives
\(\norm{S_{Q,s}-S_{R,s}}_{\op}\le(2s/N)\norm{\Sigma_Q-\Sigma_R}_{\op}\).
Inserting \(S_{Q,s}\mathsf B_{R,T}\) in the difference of the two
integrands and applying \(|\tr(AB)|\le\norm A_{\op}\norm B_*\)
with nuclear norm \(\norm\cdot_*\) yields
\begin{align}
 |c_{T,\tau}(Q)-c_{T,\tau}(R)|
 &\le\left[\frac{\sigma_A^2\tau}{N}\norm{\mathsf K_T}_*
       +\frac{\kappa\tau^2}{N^2}\norm{\mathsf B_{R,T}}_*\right]
         \norm{\Sigma_Q-\Sigma_R}_{\op}\notag\\
 &\quad+\frac{\kappa\tau}{N}
                 \norm{\mathsf B_{Q,T}-\mathsf B_{R,T}}_*.
 \label{eq:coefficient-moment-bound-proof}
\end{align}

For an optimal coupling \((X,X')\) of \(Q,R\) and Lipschitz
constants \(L_q,L_w\) of \(q_0,w_T\), Cauchy--Schwarz gives
\begin{align*}
 \norm{\Sigma_Q-\Sigma_R}_{\op}
 &\le L_q\bigl(\norm{q_0}_{L^2(Q)}
                  +\norm{q_0}_{L^2(R)}\bigr)W_2(Q,R),\\
 \norm{\mathsf B_{Q,T}-\mathsf B_{R,T}}_*
 &\le\bigl(L_q\norm{w_T}_{L^2(Q)}
                 +L_w\norm{q_0}_{L^2(R)}\bigr)W_2(Q,R).
\end{align*}
Here \(\norm{\sym(uv^\top)}_*\le\norm u\norm v\), and a second-moment
bound controls all \(L^2\) norms. Under the alternative hypothesis,
integration along line segments gives, for
\(\mathsf B_T(x)=\sym(q_0(x)w_T(x)^\top)\),
\[
 \norm{\mathsf B_T(x)-\mathsf B_T(y)}_*
 \le C'(1+\norm x^2+\norm y^2)\norm{x-y}.
\]
Cauchy--Schwarz in the coupling now gives a constant times \(W_2(Q,R)\)
under a common fourth-moment bound. In both cases
\(\|\mathsf B_{R,T}\|_*\le\|q_0\|_{L^2(R)}\|w_T\|_{L^2(R)}\),
so \eqref{eq:coefficient-moment-bound-proof} applies.

For the block map \(R_\ell\) in \eqref{eq:resnet}, the first two
spatial derivatives are bounded, while \(D_\psi R_\ell(h)\) and
\(D_hD_\psi R_\ell(h)\) are \(O(1+\|h\|)\) at fixed input \(h\).
Thus \(D_xh_\ell\) is bounded. Differentiating
\(D_\psi h_{\ell+1}=D_hR_\ell(h_\ell)D_\psi h_\ell+
D_\psi R_\ell(h_\ell)\) in \(x\) gives linear growth of
\(D_xD_\psi h_\ell\) by induction, since \(h_\ell,D_\psi h_\ell\)
grow at most linearly. This proves the bounds for \(q_0,w_T=J_0g_T\).
\end{proof}

\section{Proof of the activation-dependent cancellation}
\label[appendix]{app:activation}

\begin{proof}[Proof of \cref{prop:activation}]
Here \(h_{\psi_0}(x)=x\), \(\Sigma_Q=\Id_r\) and the only
possibly nonzero block derivatives are
\(D_{U_\ell}h_{\psi_0}(x)[B]=B\phi(V_{\ell,0}x)/L\).
By central symmetry, for \(V=V_{\ell,0}\),
\[
 \E_Q[X\phi(VX)^\top]
 =\tfrac12\E_Q[X\{\phi(VX)-\phi(-VX)\}^\top]
 =a_\phi V^\top.
\]
Thus \eqref{eq:mean-displacement} gives
\[
 (m_Q)_{U_\ell}
 =-\frac{\kappa a_\phi}{2L}(1-e^{-2\tau/N})V_{\ell,0}^\top,
 \qquad (m_Q)_{V_\ell}=(m_Q)_{c_\ell}=0.
\]
Both terms of \eqref{eq:app-averaged-response} are therefore common
to all such laws, without any independence assumption.

Head symmetry makes the difference in \eqref{eq:fourth-order} even
in \(\varepsilon\). It is \(C^4\) by bounded derivatives on the
compact head support. Warm-up fixes \(\bar\theta\), and
\eqref{eq:activation-cancellation} eliminates the quadratic term.
Taylor's formula gives \eqref{eq:fourth-order} with coefficient
equal to the fourth derivative at zero divided by \(24\).
\end{proof}

\section{Calibration densities with transverse zeros}
\label[appendix]{app:crossings}

For sign-changing calibration residuals, define on \(I=[1/N,1]\)
\[
 \mu_\theta(B)=\E_P[(I_\theta-c_\theta(X))
                    \mathbf1_{\{c_\theta(X)\in B\}}].
\]
Its density relative to the confidence law is
\(\E_P[I_\theta\mid c_\theta(X)=c]-c\). Thus
\(\Cal_P(\theta)=\norm{\mu_\theta}_{\TV}\) in the full variation
norm. Suppose that for initial perturbations \(v\),
\begin{equation}
 \mu_{\Phi_T^P(\bar\theta+v)}(\dd c)=\varrho_v(c)\dd c,
 \qquad
 \mathcal C_T(\bar\theta+v)=\int_I|\varrho_v(c)|\dd c.
 \label{eq:app-calibration-density}
\end{equation}

\begin{assumption}[Density regularity and sign stability]
\label[assumption]{ass:crossing-density}
The map \(v\mapsto\varrho_v\) is \(C^3\) into \(L^1(I)\),
with locally bounded derivatives. There are finitely many disjoint
compact intervals \(I_i\subset I^\circ\) such that
\(v\mapsto\varrho_v|_{I_i}\) is \(C^3\) into \(C^2(I_i)\).
Each interval contains exactly one reference zero
\(c_i\in\operatorname{int}(I_i)\), with
\(\varrho_0'(c_i)\ne0\). On \(I_i\), the reference derivative
has fixed sign and is bounded away from zero.

On \(I\setminus\bigcup_i I_i\), there is a fixed measurable
\(\omega(c)\in\{-1,1\}\), agreeing with
\(\operatorname{sgn}\varrho_0(c)\) wherever \(\varrho_0(c)\ne0\),
such that \(\omega(c)\varrho_v(c)\ge0\) for all small \(v\),
almost everywhere. On each \(I_i\), set
\(\omega(c)=\operatorname{sgn}\varrho_0(c)\) for \(c\ne c_i\)
and \(\omega(c_i)=1\).
\end{assumption}

Since \(\omega\in L^\infty(I)\), the fixed-sign functional
\(\mathcal F_T^{\mathrm{sign}}(v)=\int_I\omega(c)\varrho_v(c)\dd c\)
is \(C^3\). Choosing \(\omega=0\) on a zero-density tail would lose
terms such as \(\varrho_v(c)=\|v\|^2a(c)\ge0\). Moving confidence atoms
and new sign changes require separate analysis.

\begin{proposition}[Hessian contribution of moving zeros]
\label[proposition]{prop:calibration-crossing-hessian}
Under \cref{ass:crossing-density}, \(\mathcal C_T\) is
\(C^3\) near \(\bar\theta\), and
\begin{align}
 \mathcal C_T(\bar\theta+v)
 &=\mathcal C_T(\bar\theta)+D\mathcal F_T^{\mathrm{sign}}(0)[v]
       +\tfrac12D^2\mathcal F_T^{\mathrm{sign}}(0)[v,v]\notag\\
 &\quad+\sum_i
       \frac{(D\varrho_0[v](c_i))^2}{|\varrho_0'(c_i)|}
       +O(\norm v^3).
 \label{eq:app-crossing-expansion}
\end{align}
In particular,
\begin{equation}
 D^2\mathcal C_T(\bar\theta)[v,w]
 =D^2\mathcal F_T^{\mathrm{sign}}(0)[v,w]
   +2\sum_i
       \frac{D\varrho_0[v](c_i)D\varrho_0[w](c_i)}
            {|\varrho_0'(c_i)|}.
 \label{eq:app-crossing-hessian}
\end{equation}
\end{proposition}
\begin{proof}
Put \(a_i=\varrho_0'(c_i)\). The implicit function theorem gives a
\(C^2\) root \(c_i(v)\) with \(Dc_i(0)[w]=-D\varrho_0[w](c_i)/a_i\).
Uniform monotonicity persists on each \(I_i\). Except at \(c_i\) and
\(c_i(v)\), the signs of \(\varrho_v\) and \(\varrho_0\) on \(I_i\)
differ precisely between these two roots. Outside \(\bigcup_i I_i\),
\(|\varrho_v|=\omega\varrho_v\) almost everywhere. Thus
\begin{equation}
 \mathcal C_T(\bar\theta+v)
 =\mathcal F_T^{\mathrm{sign}}(v)-2\sum_i\operatorname{sgn}(a_i)
                   \int_{c_i}^{c_i(v)}\varrho_v(c)\dd c.
 \label{eq:app-moving-root-identity}
\end{equation}
The derivative of the \(i\)th integral in direction \(h\) is
\(\int_{c_i}^{c_i(v)}D\varrho_v[h](c)\dd c\), since
\(\varrho_v(c_i(v))=0\). This derivative is \(C^2\) by the root
regularity and the assumed \(C^3\) dependence into \(C^2(I_i)\).
It vanishes at zero, where differentiating once more in direction
\(w\) gives only the endpoint term
\[
 D\varrho_0[h](c_i)Dc_i(0)[w]
 =-D\varrho_0[h](c_i)D\varrho_0[w](c_i)/a_i.
\]
Multiplying by \(-2\operatorname{sgn}(a_i)\) in
\eqref{eq:app-moving-root-identity} gives \eqref{eq:app-crossing-hessian}.
Taylor's theorem now yields \eqref{eq:app-crossing-expansion}.
\end{proof}

Point evaluation at \(c\in I_i\) is continuous on \(C^2(I_i)\).
Define \(\ell_T(c)\in\Hcal\) by the first identity below for
\(B\in\Hcal\), and form the crossing matrix
\[
 D\varrho_0[(B,0)](c)=\inner{\ell_T(c)}B_{\Frob},
 \qquad
 \mathsf M_T^{\mathrm{cross}}
 =\sum_i\frac{\ell_T(c_i)^\top\ell_T(c_i)}
                    {|\varrho_0'(c_i)|}\succeq0.
\]
Taking the partial trace in \eqref{eq:app-crossing-hessian} gives
\begin{equation}
 \mathsf K_T=\mathsf K_T^{\mathrm{sign}}
                       +2\mathsf M_T^{\mathrm{cross}},
 \label{eq:app-crossing-partial-trace}
\end{equation}
where \(\mathsf K_T^{\mathrm{sign}}\) is the partial trace of
\(D^2_{HH}\mathcal F_T^{\mathrm{sign}}(0)\). Summing over the class
basis gives \(\ell_T(c_i)^\top\ell_T(c_i)\) for each rank-one form.
Since \(D_Q\succeq0\), the crossings contribute
\(-\sigma_A^2\tr(\mathsf M_T^{\mathrm{cross}}D_Q)\le0\) to
\eqref{eq:app-averaged-response}. The other terms have no prescribed sign.

\end{document}